\documentclass{article}

\usepackage[preprint]{neurips_2026}

\usepackage[utf8]{inputenc} 
\usepackage[T1]{fontenc}    
\usepackage[colorlinks=true, linkcolor=blue, citecolor=blue, urlcolor=blue]{hyperref}
\usepackage{url}            
\usepackage{booktabs}       
\usepackage{amsfonts}       
\usepackage{nicefrac}       
\usepackage{microtype}      
\usepackage{xcolor}         
\usepackage{graphicx}       
\usepackage{amsmath}
\usepackage{cleveref}
\usepackage{multirow}

\title{Tables as Graphs: A Unified GNN-Transformer Framework for In-Context Tabular Prediction}
\workshoptitle{NewInML}

\author{%
  Sebastian Geimer \\
  SAP SE \\
  \texttt{sebastian.geimer@sap.com} \\
  \And
  Fabian Jogl \\
  SAP SE \\
  \texttt{fabian.jogl@sap.com} \\
  \And
  Mojtaba Nayyeri \\
  SAP SE \\
  \texttt{mojtaba.nayyeri@sap.com} \\
}

\newcommand{\Nrow}{N_{\mathrm{row}}}        
\newcommand{\Ncol}{N_{\mathrm{col}}}        
\newcommand{\Rows}{[\Nrow]}                 
\newcommand{\Cols}{[\Ncol]}                 
\newcommand{\ri}{r}                          
\newcommand{\ci}{c}                          
\newcommand{\cx}{x_{\ri\ci}}                
\newcommand{\ty}[1]{y_{#1}}                 
\newcommand{\Ctx}{C}                        
\newcommand{\Qry}{Q}                        
\newcommand{\emdim}{d}                      
\newcommand{\Vrow}{V_{\mathrm{row}}}        
\newcommand{\Vcol}{V_{\mathrm{col}}}        
\newcommand{\Vcell}{V_{\mathrm{cell}}}      
\newcommand{\vrow}[1]{v_{#1}}               
\newcommand{\vcol}[1]{v_{#1}}               
\newcommand{\vcell}[2]{v_{(#1,#2)}}         
\newcommand{\rowemb}[1]{z_{#1}}             
\newcommand{\rowctx}[1]{\tilde{h}_{#1}}     
\newcommand{\Enc}{F}         
\newcommand{\enc}[1]{F_{#1}} 
\newcommand{\Ecol}{E_{\mathrm{col}\to\mathrm{cell}}}
\newcommand{\Ecolrev}{E_{\mathrm{cell}\to\mathrm{col}}}
\newcommand{\Erow}{E_{\mathrm{cell}\to\mathrm{row}}}
\newcommand{\Erowrev}{E_{\mathrm{row}\to\mathrm{cell}}}

\newcommand{\dbsuite}{EDB}

\newcommand{\appendixref}[1]{Appendix~\ref{#1}}
\newcommand{\sectionref}[1]{Section~\ref{#1}}
\newcommand{\tableref}[1]{Table~\ref{#1}}
\newcommand{\figureref}[1]{Figure~\ref{#1}}

\newcommand{\floatconts}[3]{#3#2\label{#1}}

\begin{document}

\maketitle

\begin{abstract}
We propose a tabular prediction model that explicitly encodes rows, column names and cells as three node types in a heterogeneous graph. Previous approaches capture only part of this structure: classical methods process rows independently, Transformer-based methods encode schema implicitly through attention patterns, and graph neural network (GNN) methods cover only a subset of node types and are limited to local message passing. In contrast, we model tables as tripartite graphs over rows, column names, and cells, whose distinct semantics warrant separate representations. We train a hybrid GNN-Transformer that uses message passing to propagate schema and value signals, together with cross-row attention for context-aware prediction. Our early results on 45 datasets indicate that the method achieves the second-highest aggregated regression score and second-highest aggregated classification accuracy, with a smaller gap on enterprise data.
\end{abstract}

\section{Introduction}
\label{sec:intro}

As tables are the dominant modality in various AI applications like enterprise systems
\citep{shwartzziv22, borisov24}, 
solving tabular prediction tasks is essential.
A table organizes data into rows, columns and cells \citep{codd70}. Each row is an observation, e.g. a single customer, and each column name is a feature describing the semantics of the column. 
Each cell holds the value one observation takes for such a feature.

Classical methods, such as RealMLP \citep{holzmueller24} or CatBoost \citep{prokhorenkova18}), predict directly from the feature vector of a single observation, learning no distinct representation for rows, columns, or cells.
Transformer-based cell-level methods \citep{gorishniy21, somepalli21} tokenize each cell value and apply attention across the cells of columns or rows. This gives every cell its own representation, while rows and column semantics are only captured by attention patterns without an explicit graph structure.
This design has been extended to cross-dataset transfer via in-context learning (TabPFN; \citealt{hollmann25}) and to column-aware cell tokens that naively incorporate column names (ConTextTab; \citealt{spinaci25}).
Graph-based methods introduce explicit node representations but cover only a subset of the three node types: instance graphs over rows \citep{du22} or feature graphs over columns \citep{guo21}. Bipartite graphs encode cell values as edge attributes between row and column nodes and do not represent them as explicit nodes \citep{you20}. 
Tripartite constructions representing all three as dedicated nodes exist but do not target tabular prediction \citep{cappuzzo20, pugnaloni25}.

As rows, column names, and cells play distinct roles, they warrant separate representations, yet no existing architecture for tabular prediction models all three as explicit typed entities together with their explicit interactions. We fill this gap with a tripartite graph over all three node types, propagating information along the table's native structure.
We further pair this graph representation with a transformer for cross-row context at inference~\citep{kossen21}. 
We refer to this as \textit{in-context} prediction, although no cross-dataset pretraining is involved as e.g. in TabPFN~\citep{hollmann25}.

We present early results towards the first architecture for tabular prediction that explicitly encodes rows, column names, and cells in tables. Our central contributions are threefold: \textbf{(1)}~we introduce a tripartite-graph representation of tabular data that ensures every element of the table is explicitly represented; \textbf{(2)}~we propose a novel hybrid GNN-Transformer that propagates information directly along the table's native structure (GNN) and learns explicit node representations aggregating global context across rows (transformer); and \textbf{(3)}~we evaluate on open-source and enterprise-grade benchmarks, showing competitiveness on real-world data.

\begin{figure}[t]
\floatconts
  {fig:tripartite}
  {
  \caption{Tables are mapped to a tripartite graph with dedicated node types for
rows, columns, and cells.
Context rows have bidirectional cell edges; query row edges are directed inward only.
\emph{Value sharing} collapses identical cell values to a single node
(e.g.\ ``Contract Type'' has two unique values, hence two cell nodes).}}
   {\includegraphics[width=1\linewidth]{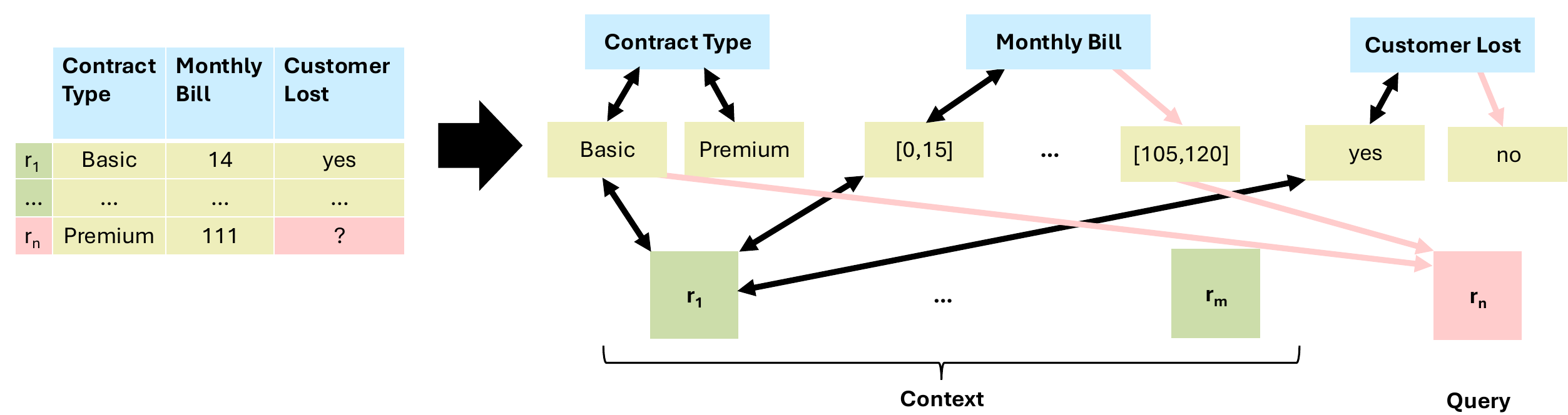}}
\end{figure}

\section{Representing Tables as Graphs}
We propose to transform tables into tripartite graphs with every row, column names, and cell represented as a node (see \sectionref{sec:data-representation} and \figureref{fig:tripartite}). Our model is a novel GNN-transformer hybrid, using a GNN to extract information from the graph-representation and a transformer to use additional context during inference (see \sectionref{sec:model-architecture}).

A table has $\Nrow$ rows and $\Ncol$ columns, and we write $[N] := \{1, \dots, N\}$.
We denote by $\cx$ the value of the cell at row $\ri \in \Rows$ and column $\ci \in \Cols$, and by $\ty{\ri}$ the target of row $\ri$.
The rows are partitioned into a labeled \emph{context} set $\Ctx \subseteq \Rows$ and an unlabeled \emph{query} set $\Qry = \Rows \setminus \Ctx$.
The labels of the context rows are known and serve both for training and as additional context at inference.
Our goal is to predict the labels of the query rows.

\subsection{Data Representation: Tripartite Graph}\label{sec:data-representation}
We represent the table as a tripartite graph $G = (V, E, \Enc)$ with one dedicated
node per row, per column, and per cell (see \figureref{fig:tripartite}).
\emph{Row nodes} $\Vrow$ aggregate a per-row representation, \emph{column
nodes} $\Vcol$ carry the column's identity, and \emph{cell nodes} $\Vcell$ hold the
individual cell values
(see \appendixref{app:datarep}).

\paragraph{Edge Types.}
We connect the three node types through two bidirectional edge families,
\emph{schema edges} and \emph{instance edges}.
Schema edges $\Ecol$ and $\Ecolrev$ connect each cell to its column node.
The edges $\Ecol$ contextualize each cell by its column identity, whereas
$\Ecolrev$ aggregate the column's value distribution into the column node.
Instance edges $\Erow$ and $\Erowrev$ connect each cell to its row node.
Along $\Erow$ the cells of a record are aggregated into its row embedding,
whereas $\Erowrev$ feed this embedding back into each cell, conditioning
it on the full record it belongs to (see \appendixref{app:datarep}).

\paragraph{Node Encodings.}
Each node $v$ is initialized with a feature vector $\enc{v} \in \mathbb{R}^{\emdim}$, where $\emdim$ is the embedding dimension.
Since tabular columns are heterogeneous, cell nodes are encoded according to their column datatype using dedicated \textsc{String}, \textsc{Num}, and \textsc{Date} schemes \citep{spinaci25}. Column nodes reuse the string encoder on the column name, and row nodes are initialized as $0$-vectors (see \appendixref{app:datarep}).

To reduce graph size, \emph{value sharing} collapses all cells in a column that share the same value into a single node (see \figureref{fig:tripartite}). 
This connects rows sharing a column value via two-hop paths, biasing the model toward rows with common feature values.
Finally, we isolate query rows so that information flows only from context to queries (see \appendixref{app:datarep}).

\subsection{Model Architecture: GNN-Transformer}\label{sec:model-architecture}
Our model processes the tripartite graph $G$ in three sequential stages. First, a \emph{GNN-Encoder} computes row embeddings from the graph structure. Then, a \emph{Cross-Row Transformer} attends over these row embeddings producing contextualized embedding for the query row.
Finally, a task head produces regression or classification predictions.
Since parameters are tied to node and edge types, not to specific columns or values, the model is instantiated independently of the table. See \appendixref{app:architecture} for details on implementation and complexity.

\paragraph{GNN-Encoder.}
Our GNN uses GATv2 layers~\citep{brody22, velickovic18} with per-relation weights, treating the four edge types as distinct channels, and outputs a structurally contextualized row embedding $\rowemb{\ri}$ for every $\ri \in \Rows$.

\paragraph{Cross-Row Transformer.}
We enrich each context embedding $z_r$, $r \in \Ctx$, with its label $\ty{\ri}$ and assign query rows a learned mask token.
An encoder-only transformer~\citep{vaswani17} then attends over all row embeddings, outputting a contextualized embedding $\rowctx{r'}$ for every query row $r' \in \Qry$. 
An attention mask lets each query attend only to the context, not to other queries. Queries are thus mutually independent and contextualized in a single parallel pass.
An MLP head~\citep{spinaci25} then maps each $\rowctx{r'}$ to a prediction.

\section{Experiments}
We evaluate on two benchmark suites (see \appendixref{app:datasets}): the open-source (OS) suite covers 31 curated tasks from OpenML CC18~\citep{bischl23} and CTR23~\citep{fischer23}, and the \dbsuite{} suite covers 14 enterprise-grade prediction tasks.
We compare tuned classical per-dataset methods (\textsc{CatBoost}, \textsc{RealMLP}) and pretrained foundation models (\textsc{TabPFN}~v2.6, \textsc{ConTextTab}).
Our model with \textsc{GATv2} message passing and is tuned alongside the classical baselines. We additionally report an untuned variant that substitutes \textsc{GATv2} with the more expressive \textsc{TCA} operator of \textsc{GraphBFF}~\citep{bechler26}.
All tuned methods use a 50-trial random search with 5-fold cross-validation and k-fold bagging \citep{erickson20}, and are ranked per dataset by accuracy and $R^2$ with significance assessed via the Friedman test.
Our model uses a $2048$-row context, a $16$-bin quantile encoding for numeric cells, and a $64$-bin quantile head for regression whose prediction is the expectation over bin centres (see \appendixref{app:hparams} and \appendixref{app:significance}).

\begin{table}[t]
\centering
\small
\caption{\textbf{Results across 45 datasets.}
Avg.\ score ($\uparrow$) and avg.\ rank ($\downarrow$) overall and per suite. Best in bold, second \underline{underlined}.}
\label{tab:main-results}
\setlength{\tabcolsep}{4pt}
\begin{tabular}{r@{\hskip2pt}c@{\hskip4pt}lcccccc}
\toprule
 & & & \multicolumn{2}{c}{\textit{Avg.\ score} $\uparrow$}
     & \multicolumn{3}{c}{\textit{Avg.\ rank} $\downarrow$} \\
\cmidrule(lr){4-5}\cmidrule(lr){6-8}
 & & Method
   & Reg.\ $R^2$ & Clf.\ Acc
   & All & OS & \dbsuite{} \\
 & & & ($n$=19) & ($n$=26)
   & ($n$=45) & ($n$=31) & ($n$=14) \\
\midrule
 & & \textsc{CatBoost}~\small{(HPO)}
  & 0.598 & \textbf{0.781}
  & \underline{2.589} & \underline{2.403} & \underline{3.000} \\
 & & \textsc{RealMLP}~\small{(HPO)}
  & \textbf{0.675} & 0.759
  & \textbf{2.311} & \textbf{1.790} & 3.464 \\
\midrule
 & & \textsc{TabPFN}~v2.6
  & 0.611 & 0.668
  & 4.600 & 4.000 & 5.929 \\
 & & \textsc{ConTextTab}
  & 0.622 & 0.754
  & 3.611 & 4.145 & \textbf{2.429} \\
\midrule\midrule
\small \textbf{Ours} & & \textsc{GNN-GAT-Transformer}~\small{(HPO)}
  & \underline{0.653} & 0.754
  & 3.922 & 4.274 & 3.143 \\
 \small \textbf{Ours} & & \textsc{GNN-BFF-Transformer}~\small{(default)}
  & 0.646 & \underline{0.760}
  & 3.967 & 4.387 & 3.036 \\

\bottomrule
\end{tabular}
\end{table}

\paragraph{Results.}
\tableref{tab:main-results} reports average score and rank per method. In terms of absolute predictive quality, \textsc{GNN-GAT-Transformer}\ achieves the second-highest regression score ($R^2{=}0.653$) and the untuned \textsc{GNN-BFF-Transformer}\ the second-highest classification accuracy (\textsc{Acc}{=}0.760), trailing only \textsc{RealMLP} and \textsc{CatBoost} respectively. This shows that our graph-based approach performs in the range of the leading classical baselines in aggregate score, with no single method dominating both metrics.
While per-dataset ranks on OS tasks remain behind the 
classical baselines, the gap narrows on 
\dbsuite{} tasks. Although this test is limited to only 14 tasks, no differences among methods reach significance on this suite. This suggests that the graph inductive bias is particularly effective on structured business data.


\section{Conclusion}
Since rows, column names, and cells play distinct roles in tabular data, we model tables as tripartite graphs with dedicated node types for each and train a hybrid GNN-Transformer that propagates information along the table's native structure and adds cross-row context for instance-level reasoning. 
Our models trail the classical baselines on open-source tasks 
and close much of this gap on structured business data.

\paragraph{Limitations and Future Work.}
As an early-stage study, several aspects remain open.
A broader evaluation beyond our 45 open-source and enterprise-grade tasks would strengthen generality, as would a systematic analysis across enterprise-specific characteristics such as high-cardinality, imbalanced targets and covariate drift~\citep{klein24, kim26}.
The tripartite graph also extends naturally beyond single-table prediction to multi-table joins, knowledge-graph attachments, and causal graphs, since new entities reduce to additional node or edge types.
Finally, more expressive message passing and cross-dataset pretraining toward an in-context pretrained tabular foundation model are promising directions.

\section*{Acknowledgements}
This work originated from a Bachelor's thesis written by Sebastian Geimer in 
cooperation with SAP SE and the Cooperative State University of Baden-Württemberg (DHBW). 
We thank Martin Zaefferer for his academic supervision as well as Johannes Hoffart and 
Markus Kohler for providing the opportunity to conduct this research and fostering 
the research environment in the field of business AI and business foundation models.

\bibliographystyle{plainnat}
\bibliography{bibliography_cleaned}

\appendix

\section{Model Details}\label{appendix-model}

\subsection{Data Representation Details}\label{app:datarep}

\paragraph{Node Types.}
For every row $\ri \in \Rows$, column $\ci \in \Cols$, and cell $(\ri,\ci)$,
we introduce dedicated nodes $\vrow{\ri} \in \Vrow$, $\vcol{\ci} \in \Vcol$,
and $\vcell{\ri}{\ci} \in \Vcell$, forming three disjoint sets with
$V = \Vrow \cup \Vcol \cup \Vcell$.

\paragraph{Edge Types.}
Formally, $\Ecol = \{(\vcol{\ci}, \vcell{\ri}{\ci}) \mid \ri \in \Rows,\ \ci \in \Cols\}$,
and the remaining three sets follow analogously, giving the full edge set
$E = \Ecol \cup \Ecolrev \cup \Erow \cup \Erowrev$.

\paragraph{Node Encodings.}
Each node $v$ is initialized with a feature vector $\enc{v}$ in $\mathbb{R}^{\emdim}$, where $\emdim$ is the embedding dimension.
Since tabular columns are heterogeneous, we encode each \emph{cell} node according to the datatype of its column, using a dedicated scheme for \textsc{String}, \textsc{Num}, and \textsc{Date} values \citep{spinaci25}.
\textsc{String} cell nodes pass the value through a frozen sentence encoder (\texttt{all-MiniLM-L6-v2}) \citep{huggingface21} and project it to $\mathbb{R}^{\emdim}$.
\textsc{Num} cell nodes are mapped to learnable quantile-bin embeddings, where the bin boundaries are estimated from the context rows only to prevent leakage from the query rows.
\textsc{Date} cell nodes are the sum of learnable embeddings for the year, month, day, and weekday components.
\emph{Column} nodes are initialized from the column name via the same sentence encoder as \textsc{String} cell nodes.
\emph{Row} nodes are initialized to $\emdim$-dimensional $0$-vectors.

\paragraph{Query Isolation.}
Query rows must not influence other queries. We enforce this by removing the outgoing instance edges of every query row $r \in Q$ and the schema edges of cells exclusive to query rows, so that information can only flow from context to queries.
\subsection{Architecture Details}\label{app:architecture}

\paragraph{Implementation Details} The GNN-Encoder normalizes within each relation~\citep{schlichtkrull18} and applies a residual connection after each layer~\citep{kipf17, he16}.
The Cross-Row Transformer follows a pre-norm design~\citep{xiong20} with GELU activations~\citep{hendrycks16}.

\paragraph{Complexity and Scalability}\label{app:complexity}
Our model in the chosen configuration has ${\approx}1.06$M trainable parameters, excluding the frozen sentence encoder.
As all weights are tied to node and edge types rather than to specific rows or columns, this count is independent of the table dimensions $\Nrow$ and $\Ncol$, and the graph encoder holds roughly half of it since each of the four relations carries its own \textsc{GATv2} transformation.
For a forward pass, each row contributes ${\approx}\Ncol$ cell nodes with their edges, so the GNN-Encoder scales linearly as $O(L\,|\Ctx\cup\Qry|\,\Ncol\,d)$, whereas the Cross-Row Transformer applies full pairwise attention over the row embeddings and scales as $O(T\,|\Ctx\cup\Qry|^2\,d)$ (hyperparameters in \tableref{tab:hparams-paper}).
The quadratic attention term dominates as the context grows, so inference cost is governed by the chosen context size rather than the full table.

\section{Experimental Details}\label{appendix-experiments}

\subsection{Setup}\label{app:setup}

Our proposed architecture uses \textsc{GATv2} message passing and is trained per dataset with 50-trial random hyperparameter search~\citep{bergstra12} and 5-fold cross-validation, averaging fold models at inference ($k$-fold bagging)~\citep{erickson20}.
All baselines are tuned and evaluated identically, with training details and per-method search spaces given in \appendixref{app:hparams}.
In an additional experiment, we substitute \textsc{GATv2} with the \textsc{TCA} operator of \textsc{GraphBFF}~\citep{bechler26} under fixed default parameters to assess the impact of more expressive message passing without additional tuning.
Methods are ranked per dataset with accuracy and $R^2$ as per-task metrics. Statistical significance is assessed for the ranking via the Friedman test~\citep{demsar06} with Shaffer-static post-hoc correction~\citep{garcia08} (see \appendixref{app:significance}).
All experiments used NVIDIA V100 (16~GiB) GPUs and an 
A100 (80~GiB) for datasets exceeding the 16~GiB memory limit.
\subsection{Datasets}\label{app:datasets}

\paragraph{Open-Source Benchmark}
The OS suite is derived from the 107 tasks of OpenML CC18~\citep{bischl23} and CTR23~\citep{fischer23}.
Three filters are applied: tasks where AutoGluon~\citep{erickson20} fails to exceed the naive baseline by at least 20\% relatively or 10 percentage points ($-$16), tasks where AutoGluon reaches ${\geq}$99\% of the perfect score ($-$22), and tasks with fewer than 4{,}096 rows ($-$38), yielding 31 tasks spanning binary classification (9), multiclass classification (6), and regression (16). While the filtering is necessary to provide a full context set of 2{,}048 rows without sacrificing a meaningful test split, it excludes the small-data regime in which pretrained foundation models are expected to perform better.

\paragraph{\dbsuite{} Benchmark}
The \dbsuite{} benchmark covers 14 prediction tasks on business-relevant enterprise data, spanning multiclass classification (11) and regression (3).
Each task uses a temporal train/test split.
This benchmark is not publicly available.

\newpage
\subsection{Hyperparameters and Training Details}\label{app:hparams}

\paragraph{GNN-GAT-Transformer}
\tableref{tab:hparams-paper} lists all hyperparameters of the proposed model.
Fixed parameters are not part of the search.
Tuned parameters show the distribution used in the 50-trial random search (Optuna \texttt{RandomSampler}, seed~42).
Trial~1 is the default configuration; Trials 2--50 are independently drawn random samples reused across all datasets.
The default depths $L=4$ and $T=2$ are used directly by the 
untuned \textsc{GNN-BFF-Transformer}. For the tuned 
\textsc{GNN-GAT-Transformer}, $L$ and $T$ are selected per 
dataset from $\{1,2,3,4\}$.

\begin{table}[h]
\centering
\small
\caption{\textbf{GNN-GAT-Transformer hyperparameters.}
Fixed parameters are marked with ``---'' in the search space column.}
\label{tab:hparams-paper}
\begin{tabular}{lll}
\toprule
Parameter & Default & Search space \\
\midrule
\multicolumn{3}{l}{\textit{Architecture}} \\
Hidden dimension $d$                    & 128             & --- \\
Attention heads (GNN \& Transformer)    & 4               & --- \\
Feed-forward width                      & $4d=512$        & --- \\
GNN layers $L$                          & 4               & $\{1,2,3,4\}$ \\
Cross-Row Transformer layers $T$        & 2               & $\{1,2,3,4\}$ \\
GNN dropout $p_{\mathrm{gnn}}$          & 0.1             & uniform $[0,0.3]$ \\
Cross-Row Transformer dropout $p_{\mathrm{cr}}$ & 0.1    & uniform $[0,0.3]$ \\
\midrule
\multicolumn{3}{l}{\textit{Encoding}} \\
Sentence encoder                        & \texttt{all-MiniLM-L6-v2} & --- \\
Numeric quantile bins                   & 16              & --- \\
Regression target bins                  & 64              & --- \\
\midrule
\multicolumn{3}{l}{\textit{Optimisation}} \\
Optimiser                               & AdamW           & --- \\
Learning rate $\eta$                    & $5{\times}10^{-4}$ & log-uniform $[10^{-4},\,5{\times}10^{-3}]$ \\
Weight decay $\lambda$                  & $10^{-4}$       & log-uniform $[10^{-6},\,10^{-3}]$ \\
Warmup fraction                         & 0.05            & --- \\
Gradient clipping                       & 1.0             & --- \\
Batch size                              & 128             & --- \\
Max epochs                              & 100             & --- \\
Early stopping patience                 & 16 epochs       & --- \\
\midrule
\multicolumn{3}{l}{\textit{Evaluation}} \\
Cross-validation folds                  & 5               & --- \\
Inference bagging $B$                   & 8               & --- \\
\bottomrule
\end{tabular}
\end{table}

\paragraph{Baseline Search Spaces}
The search spaces for \textsc{XGBoost}, \textsc{CatBoost}, and \textsc{RealMLP} follow the
\texttt{tabarena} and \texttt{tabarena-new} configurations of \textsc{TabArena}~\citep{erickson20}
as used by \textsc{ConTextTab}~\citep{spinaci25}, implemented via
\texttt{pytabkit}~\citep{holzmueller24}.
All three baselines use 50-trial random search with 5-fold cross-validation.
\textsc{TabPFN}~v2.6 and \textsc{ConTextTab} are used without additional tuning. Both use a context size of 2048 samples.

\newpage
\subsection{Statistical Significance}\label{app:significance}

All tests use the Friedman rank test \citep{demsar06} with Shaffer-static post-hoc correction~\citep{garcia08}.
$^*$ marks pairs significant at $\alpha{=}0.05$. Proposed methods are shown in \textbf{bold}.

\begin{table}[h]
\centering
\small
\caption{\textbf{Shaffer-adjusted $p$-values across all three evaluation scopes.}
All: $n{=}45$, $\chi^2{=}52.88$, $p{=}3.56{\times}10^{-10}$;
OS: $n{=}31$, $\chi^2{=}59.73$, $p{=}1.38{\times}10^{-11}$;
\dbsuite{}: $n{=}14$, $\chi^2{=}30.88$, $p{=}9.91{\times}10^{-6}$.
A ranks above B by average rank in the combined scope.}
\label{tab:pvals-paper}
\setlength{\tabcolsep}{4pt}
\begin{tabular}{ll rrr}
\toprule
A & B & All ($n$=45) & OS ($n$=31) & \dbsuite{} ($n$=14) \\
\midrule
\multicolumn{5}{l}{\textit{Significant in all three scopes}} \\
\midrule
\textsc{RealMLP}  & \textsc{TabPFN}~v2.6  & $<$0.001$^*$ & $<$0.001$^*$ & 0.0049$^*$ \\
\textsc{CatBoost} & \textsc{TabPFN}~v2.6  & $<$0.001$^*$ & 0.0055$^*$   & 0.0003$^*$ \\
\midrule
\multicolumn{5}{l}{\textit{Significant in combined and OS scopes}} \\
\midrule
\textsc{RealMLP}  & \textbf{GNN-BFF-Transformer}   & 0.0003$^*$   & $<$0.001$^*$ & 1.0000 \\
\textsc{RealMLP}  & \textbf{GNN-GAT-Transformer}   & 0.0004$^*$   & $<$0.001$^*$ & 1.0000 \\
\textsc{CatBoost} & \textbf{GNN-BFF-Transformer}   & 0.0048$^*$   & 0.0003$^*$   & 0.9597 \\
\textsc{CatBoost} & \textbf{GNN-GAT-Transformer}   & 0.0072$^*$   & 0.0008$^*$   & 1.0000 \\
\textsc{RealMLP}  & \textsc{ConTextTab}   & 0.0069$^*$   & $<$0.001$^*$ & 1.0000 \\
\midrule
\multicolumn{5}{l}{\textit{Significant in OS scope only}} \\
\midrule
\textsc{CatBoost}          & \textsc{ConTextTab}  & 0.0668 & 0.0017$^*$   & 1.0000 \\
\midrule
\multicolumn{5}{l}{\textit{Significant in \dbsuite{} scope only}} \\
\midrule
\textsc{ConTextTab}        & \textsc{TabPFN}~v2.6 & 0.0852 & 1.0000       & $<$0.001$^*$ \\
\textbf{GNN-GAT-Transformer}        & \textsc{TabPFN}~v2.6 & 0.5143 & 1.0000       & 0.0008$^*$ \\
\textbf{GNN-BFF-Transformer}        & \textsc{TabPFN}~v2.6 & 0.4333 & 1.0000       & 0.0004$^*$ \\
\midrule
\multicolumn{5}{l}{\textit{Not significant in any scope}} \\
\midrule
\textsc{RealMLP}           & \textsc{CatBoost}    & 0.9625 & 1.0000       & 1.0000 \\
\textsc{ConTextTab}        & \textbf{GNN-GAT-Transformer}  & 1.0000 & 1.0000       & 1.0000 \\
\textsc{ConTextTab}        & \textbf{GNN-BFF-Transformer}  & 1.0000 & 1.0000       & 1.0000 \\
\textbf{GNN-GAT-Transformer}        & \textbf{GNN-BFF-Transformer}  & 0.9103 & 0.8122       & 1.0000 \\
\bottomrule
\end{tabular}
\end{table}

\end{document}